\documentclass[10pt,twocolumn,letterpaper]{article}

\usepackage[pagenumbers]{iccv} %

\usepackage{pifont}  %

\definecolor{iccvblue}{rgb}{0.21,0.49,0.74}
\usepackage[pagebackref,breaklinks,colorlinks,allcolors=iccvblue]{hyperref}

\newcommand{\yifan}[1]{}

\def\paperID{*****} %
\def\confName{ICCV}
\def\confYear{2025}

\title{Patronus: Lighting as Geometric Supervision for 3D Gaussian Splatting}

\author{Yifan Liu \\ Stanford University}

\begin{document}
\maketitle
\begin{abstract}
While substantial work targets unreliable geometry in 3D Gaussian Splatting (3DGS), lighting is rarely used as geometric
supervision. This paper proposes supervision from shadows, based on a simple fact: where there is no shadow,
nothing stands between the surface and the light.
We turn this into Patronus, a shadow-consistency loss that suppresses Gaussians blocking the light from lit pixels.
The required shadow maps and light positions are predicted from the input images alone by a lightweight network
trained only on simulated houses, and the loss plugs into existing 3DGS optimization pipelines without modification.
With 20 training views on three simulated and three real indoor benchmarks, the loss removes half of the floater
mass of 3DGS on average and lowers its depth error by 21\%, at unchanged PSNR. Added to existing methods, including a
dedicated floater-removal method, it removes a further 35\% of their floaters on average.
These results show that geometric constraints can come from unexpected physical side channels, and invite broader use
of physically grounded cues in 3D computer vision. Code is at \url{https://github.com/liuyifan22/shadow}.
\end{abstract}

\section{Introduction}
\label{sec:intro}

\begin{figure}[t]
  \centering
  \includegraphics[width=\linewidth]{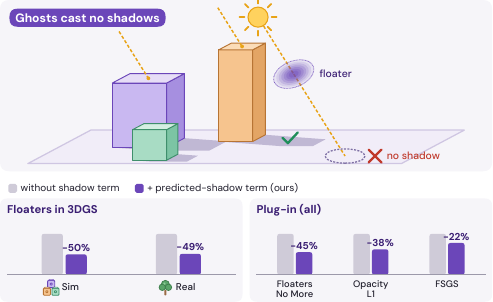}
  \caption{\textbf{Ghosts cast no shadows.} A real occluder shadows the floor (\ding{51}); a floating
  Gaussian on a lit ray leaves no shadow (\ding{55}), so the shadow map reveals it as spurious.
  Bottom: floater reduction from our shadow term in 3DGS and on top of existing methods
  (20 training views; without the term $=100$; means over the three simulated and three real
  benchmarks, plug-in over all six.}
  \label{fig:teaser}
  \vspace{-0.6em}
\end{figure}

The 3D world is far richer than its RGB images, yet much of 3D computer vision still works by lifting images
or videos into 3D. Seen from images alone, many 3D problems are ill-posed. In 3D Gaussian Splatting
(3DGS)~\cite{kerbl3Dgaussians}, for example, many arrangements of Gaussians reproduce the same training views, and only
some of them are the real geometry. This paper argues that intuitive, physically grounded cues such as light and shadow
can remove some of this ambiguity, and that 3D vision uses them far less than it could.

Intuitive physics tells us that empty space casts no shadow. When something solid stands between a light and a
surface, the surface receives less light and a shadow appears; when nothing does, the surface stays lit. So if a
model places matter between a lit surface and the light, the model is wrong (\cref{fig:teaser}): ghosts cast no
shadows.

This piece of folklore applies directly to 3DGS, where floating Gaussians (floaters) have long been a nuisance
and a research topic of their own. Floaters exist because 3DGS is supervised by RGB alone: the loss is defined in the
image plane and carries no 3D prior. A Gaussian hovering in free space is a cheap way to lower the photometric error of
a few training views, and nothing in the loss tells the optimizer that it is not
real~\cite{barron2022mipnerf360,warburg2023nerfbusters,philip2023floaters}. Shadows are one of the 3D cues this
supervision ignores, and they are exactly the cue that exposes floaters. 
If we know where the light is and which pixels
are lit, every Gaussian between a lit surface point and the light would block light that, according to the image, arrives
unblocked. Such a Gaussian is a ghost: it cannot physically exist.

We turn this intuition into a loss term for 3DGS optimization, which we call Patronus\footnote{\textit{Patronus} is a luminous spell in the novel \textit{Harry Potter}. It is used to drive off Dementors by wizards, and floating Gaussians by researchers.}(\cref{sec:loss}).
Opacity in 3DGS already means ``blocks light'', so the term needs nothing beyond the Gaussians' existing attributes:
it renders the shadow that the Gaussians cast from the light onto the visible surfaces, and penalizes itself wherever
the image says the surface is lit. Shadowed pixels are left alone, so real occluders are never pushed to cast more
shadow.
With ground-truth shadows on the iTHOR rooms and 20 training views, the term halves the floater mass and lowers
the depth error by 29\% at no cost in PSNR
(\cref{sec:rq1}).

Real images come without shadow maps or light positions. We therefore train a straightforward shadow predictor
(\cref{sec:predictor}): a pretrained DINOv3 encoder~\cite{simeoni2025dinov3} with a pixel decoder that outputs the
shadow map and a small transformer decoder that outputs the lights. Light rays predicted in the individual views are
triangulated into one light position, which then stays fixed while the Gaussians are optimized. To train the predictor
we take the simplest route available: ray-traced renders of procedurally generated houses from a single simulator and
a single synthetic dataset, ProcTHOR~\cite{deitke2022procthor}. No real image is used for training.

Shadows are far easier to predict than geometry, and the predictor generalizes: it reaches a shadow F1 of 0.69--0.75
on rooms it has never seen, including ReplicaCAD rooms built from an unseen asset library (\cref{sec:rq2}). Its shadows
are good enough to drive the term.
On three simulated and three real benchmarks with 20 training views, the term lowers the floater mass of 3DGS in
all 32 scenes, by half on average, and lowers its depth error by 21\% on average, while PSNR stays within 0.5\,dB on every
benchmark (\cref{sec:rq3}).

Finally, the term is a plug-in: added to opacity
regularization~\cite{kheradmand20243d}, to a dedicated floater-removal method~\cite{philip2023floaters}, and to a
few-view method~\cite{zhu2024fsgs}, it removes a further
35\% of their floater mass on average. It also lowers the floaters of DN-Splatter~\cite{turkulainen2025dnsplatter},
a strong method with depth and normal priors, in two thirds of the scenes (\cref{sec:rq4}).

Our contributions are twofold:
\begin{itemize}
  \item A simple, plug-and-play lighting supervision term for 3DGS that improves geometry and targets the long-standing
  problem of floating Gaussians, using only the Gaussians' existing attribute of opacity.
  \item A shadow and light predictor, trained only on easily generated simulator data, that makes the term
  usable on real captures without known lighting.
\end{itemize}

More broadly, this proof-of-concept suggests that the physical world still holds much guidance that 3D computer
vision has yet to exploit. Applying an intuitive fact, ``nothing solid can stand in the light without casting a
shadow'', to the long-standing floater problem of 3DGS is one piece of early evidence.

Scaling up models trained on 2D RGB data has transformed the field, and we do not argue against it. But 3D
vision may need more than scale: much of the physics that links images to geometry, such as how light travels and where
it is blocked, is not yet modeled, and it is too early to conclude that scale alone will recover it efficiently. Ancient folklore may still have something to teach a modern 3D reconstruction algorithm. We therefore
invite the community to model 3D physics explicitly alongside, and ideally before, scaling up RGB-based models.

\section{Related Work}
\label{sec:related}

\noindent\textbf{Floater removal.}
Floaters are a long-standing failure mode of radiance fields.
NeRF-era remedies regularize the density along each ray~\cite{barron2022mipnerf360,yang2023freenerf}, rescale the gradients of near-camera regions~\cite{philip2023floaters}, or remove floaters with a learned 3D prior or an uncertainty field~\cite{warburg2023nerfbusters,goli2024bayesrays}.
For 3DGS~\cite{kerbl3Dgaussians}, this is a well-known challenge. Methods regularize or prune the Gaussians~\cite{kheradmand20243d,sabour2024spotlesssplats,ye2024absgs,fang2024minisplatting}, add monocular depth and normal priors~\cite{zhu2024fsgs,xiong2023sparsegs,li2024dngaussian,chung2024depthreg,turkulainen2025dnsplatter}, or target floaters directly~\cite{wang2025stablegs,wang2025lowfrequency,yang2026tidigs,wang2026freesplatpp,shivottam2026cleangs}.
All of them draw their signal from the input images.
Patronus adds a different cue, the lighting of the scene, and as a single loss term it stacks on top of them; we
test it on five such base methods.

\noindent\textbf{Shadows in 3D vision.}
Shadows have long constrained shape: shadow carving~\cite{savarese2001shadow,savarese2007shadow} removes volume that would cast a shadow where none is observed, the principle our loss follows.
Neural fields reconstruct geometry from shadows under known or controlled lights~\cite{tiwary2022shadows,yang2022s3nerf,ling2023shadowneus}, model light visibility for inverse rendering~\cite{srinivasan2021nerv,zhang2021nerfactor,gardner2024neusky,lin2025urbanir}, and refine satellite surfaces with sun shadows~\cite{derksen2021snerf,mari2022satnerf,mari2023eonerf}.
For 3DGS, shadows have been used for satellite and drone imagery~\cite{aira2025eogs,luo2026shadowgs,du2026s3cgs}, human avatars~\cite{bolanos2024gaussianshadow} and relighting~\cite{gao2024relightable,liang2024gsir,bi2024gs3}.
These methods need known lights or model shadows to explain appearance in some domains.
We use the shadows of uncontrolled indoor lights with no additional input: a learned predictor supplies shadows and lights, and the shadows only constrain the opacity of lit free space.

\section{Method}
\label{sec:method}
\begin{figure*}[t]
  \centering
  \includegraphics[width=\textwidth]{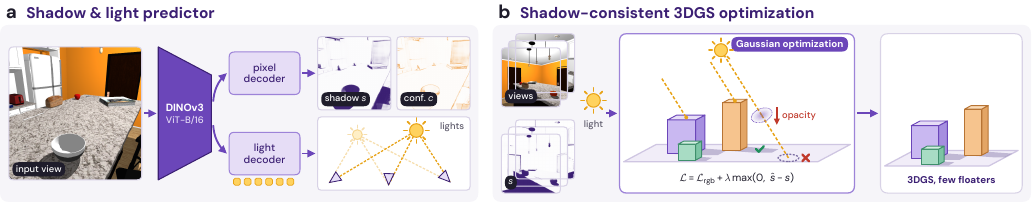}
  \caption{\textbf{Overview.} (a) From each input view, a DINOv3 encoder with a pixel decoder predicts a shadow map $s$
  (and a per-pixel confidence $c$, which only an ablation uses); a light decoder predicts the lights, a varying number of them with
  different strengths, which are triangulated across views. (b) During 3DGS optimization, shadow maps $\hat{s}$ are rendered from the fixed light. The
  one-sided term penalizes Gaussians that shadow pixels predicted as lit, pushing down the opacity of floaters, while
  shadowed pixels leave true geometry untouched.}
  \label{fig:method}
\end{figure*}

\subsection{Overview}
\label{sec:overview}

Our method is \textbf{deliberately simple} (\cref{fig:method}). It adds a single loss term, Patronus, to the optimization of 3D
Gaussian Splatting~\cite{kerbl3Dgaussians}. The term needs two inputs per training view: a shadow map $S$, which marks the
pixels that the light does not reach, and the position of the light. On real images both come from a shadow predictor
trained in simulation (\cref{sec:predictor}). Nothing else changes: the representation, the renderer, the RGB loss and
the densification schedule are those of the method the term is added to.

\subsection{Patronus: the loss term}
\label{sec:loss}

\noindent\textbf{Shadows from existing opacities.}
Each Gaussian $k$ has an opacity $\alpha_k$ and a footprint $G_k(\mathbf{x})$ that falls off from its center. The 3DGS
renderer already treats $\alpha_k G_k(\mathbf{x})$ as the fraction of a camera ray that the Gaussian absorbs at
$\mathbf{x}$. We read it the same way for light: the transmittance from a point $\mathbf{x}$ to a point light at
$\boldsymbol{\ell}$ is
\begin{equation}
  T(\mathbf{x}) = \prod_{k \in \mathcal{O}(\mathbf{x})} \bigl(1 - \alpha_k G_k(\mathbf{x}_k^\ast)\bigr),
  \qquad \hat{S}(\mathbf{x}) = 1 - T(\mathbf{x}),
  \label{eq:transmittance}
\end{equation}
where $\mathcal{O}(\mathbf{x})$ are the Gaussians on the segment from $\mathbf{x}$ to $\boldsymbol{\ell}$, evaluated
where the segment passes them ($\mathbf{x}_k^\ast$), and $\hat{S}(\mathbf{x})\in[0,1]$ is the shadow the model casts on
$\mathbf{x}$. Because opacity in 3DGS is view-independent, a Gaussian that is opaque enough to be seen by the cameras
also blocks the light; a floater cannot stay visible to the RGB loss while being transparent to the shadow term.

\noindent\textbf{The loss.}
In each training view we render depth $D$ and accumulated opacity $A$ as usual, and lift every pixel $u$ with
$A(u)>0.5$ to its surface point $\mathbf{x}_u = \mathbf{o} + D(u)\,\mathbf{r}_u$. The points are detached from the
graph, so the term moves only the occluders and never the surface itself. Patronus penalizes shadow that the model casts
on pixels the image shows as lit:
\begin{equation}
  \mathcal{L}_{\mathrm{P}} = \frac{1}{|\mathcal{U}|} \sum_{u \in \mathcal{U}}
  \max\bigl(0,\ \hat{S}(\mathbf{x}_u) - \tilde{S}(u)\bigr),
  \label{eq:loss}
\end{equation}
where $\mathcal{U}$ is a random subset of the lifted pixels and $\tilde{S}$ is the shadow map dilated by a small
max-filter, which forgives blurred shadow edges. The term is added to the RGB loss with a weight $\lambda$,
$\mathcal{L} = \mathcal{L}_{\mathrm{RGB}} + \lambda\,\mathcal{L}_{\mathrm{P}}$. A lit pixel states that the segment from its surface point to the light
is empty, so every Gaussian on that segment is pushed toward zero opacity, after which standard pruning removes it, or
off the segment. The loss is one-sided on purpose. Shadowed pixels contribute nothing, so the term never asks the model
to create an occluder; this matters on real scenes, where shadows are often cast by objects that the reconstruction does
not contain, such as furniture outside the captured region. A symmetric loss would build Gaussians to cast them.

\noindent\textbf{Self-shadowing.}
A surface must not shadow itself. We evaluate $T$ at a small distance $b(u)$ before $\mathbf{x}_u$ along the segment,
with $b(u) = b_0 + \kappa\,\sigma_z(u)$: a fixed offset $b_0$ plus a multiple of $\sigma_z(u)$, the spread of the
Gaussians' depths along the camera ray of $u$. A surface that is still fuzzy early in training therefore cannot shadow
its own front.

\noindent\textbf{Implementation.}
We compute \cref{eq:transmittance} with opacity shadow maps on top of gsplat~\cite{ye2024gsplat}. From the light we render a cube map of six faces, each as a stack
of $K$ accumulated-opacity images, where slice $k$ contains only the Gaussians closer to the light than distance $d_k$.
$T(\mathbf{x})$ is read from the slice stack by bilinear interpolation in the face and linear interpolation between
slices at distance $\lVert\mathbf{x}-\boldsymbol{\ell}\rVert - b(u)$. The term starts after an RGB-only warm-up, when
the rendered depth is meaningful, and its gradients do not enter the densification statistics, so floaters are carved
rather than split. Hyperparameters are listed in \cref{sec:supp_impl}.

\noindent\textbf{Plug and play.}
The term touches only the Gaussians' means, scales, rotations and opacities through \cref{eq:transmittance}. It makes no
assumption about how the method it is added to renders color, regularizes opacity, densifies or samples views, so it can
be added to any 3DGS optimization. We add it unchanged to plain 3DGS, to opacity
regularization~\cite{kheradmand20243d}, to gradient scaling~\cite{philip2023floaters}, to a few-view
method~\cite{zhu2024fsgs} and to depth and normal priors~\cite{turkulainen2025dnsplatter}.

\begin{figure*}[t]
  \centering
  \includegraphics[width=\textwidth]{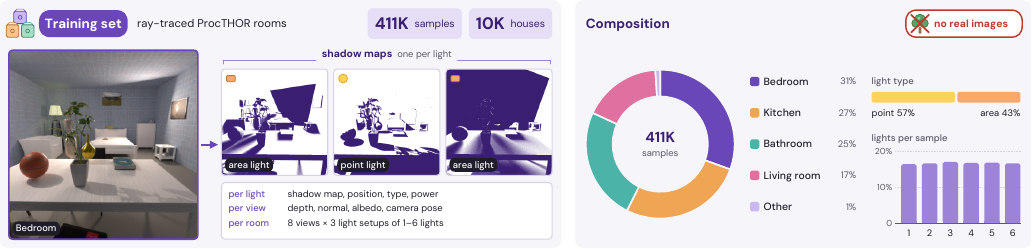}
  \caption{\textbf{Training data.} The predictor is trained on 411K ray-traced renders of 10K ProcTHOR houses, each with
  one shadow map per light. No real images are used for training; real scenes only for evaluation.}
  \label{fig:dataset}
\end{figure*}

\subsection{Shadow predictor}
\label{sec:predictor}

Real images come without shadow maps or light positions. Predicting them is a much easier problem than predicting
geometry: a shadow map is a per-pixel labeling of the image with strong local cues (a darker region with a sharp or soft
boundary, aligned with an occluder), whereas geometry is metric and three-dimensional. We therefore predict shadows and
lights from each image, and benefit the geometry during the optimization, climbing a ladder of complexity.

\noindent\textbf{Network.}
The predictor (\cref{fig:method}a) is a pretrained DINOv3 ViT-B/16 encoder~\cite{simeoni2025dinov3}, fine-tuned, followed
by two decoders. A pixel decoder fuses features from four encoder blocks into per-pixel embeddings at half the input
resolution, in the spirit of DPT~\cite{ranftl2021dpt}. A transformer decoder~\cite{carion2020detr} with six light queries
predicts, for each query, a brightness, the direction and distance of the light in the camera frame, and a light type
(point or area). A query whose brightness is near zero predicts no light, so the number of lights varies per
image, from one to six, each with its own strength. The shadow map of each light is the sigmoid of the dot product between its query embedding and the pixel
embeddings, and the shadow map $S$ that we use is their brightness-weighted average. Predictions are matched to the
ground-truth lights with Hungarian matching. In a scene, the per-view light rays are triangulated into world positions
with RANSAC and weighted least squares; we use the best-supported light.

\noindent\textbf{Data.}
We render the training set in simulation (\cref{fig:dataset}). We use the 10K ProcTHOR houses~\cite{deitke2022procthor},
place cameras inside rooms at eye height, and add one to six point or area lights per image. Each image is ray-traced
with SAPIEN~\cite{xiang2020sapien}, and its per-light shadow maps are rendered alongside, giving 411K training images. The
labels are purely geometric: a dark but lit surface is labeled lit. We use no real images and no other dataset; the shadow-map renderer and dataset statistics are in \cref{sec:supp_data}.

\section{Experiments}
\label{sec:exp}

\begin{table*}[t]
  \centering
  \footnotesize
  \setlength{\tabcolsep}{3.5pt}
  \begin{tabular}{lcccccccccccc}
  \toprule
 & \multicolumn{4}{c}{iTHOR (sim.)} & \multicolumn{4}{c}{Replica (sim., OOD)} & \multicolumn{4}{c}{HM3D (sim., real textures)} \\
\cmidrule(lr){2-5} \cmidrule(lr){6-9} \cmidrule(lr){10-13}
 Method & PSNR$\uparrow$ & Dep.$\downarrow$ & Mass$\downarrow$ & Share$\downarrow$ & PSNR$\uparrow$ & Dep.$\downarrow$ & Mass$\downarrow$ & Share$\downarrow$ & PSNR$\uparrow$ & Dep.$\downarrow$ & Mass$\downarrow$ & Share$\downarrow$ \\
\midrule
3DGS~\cite{kerbl3Dgaussians} & 19.82 & 11.18 & 100 & 5.55 & 20.11 & 17.86 & 100 & 4.88 & 20.40 & 3.76 & 100 & 3.69 \\
Opacity L1~\cite{kheradmand20243d} & 19.50 & 8.75 & 76 & 4.65 & 20.08 & 10.04 & 100 & 5.38 & 20.02 & \textbf{3.38} & 80 & 2.96 \\
Floaters No More~\cite{philip2023floaters} & 19.93 & 10.60 & 109 & 6.14 & 20.15 & 16.67 & 87 & 4.16 & 20.44 & 3.74 & 102 & 3.69 \\
FSGS~\cite{zhu2024fsgs} & \textbf{20.99} & 18.11 & 184 & 4.81 & \textbf{22.22} & 17.34 & 111 & 1.63 & \textbf{21.92} & 11.79 & 217 & 2.72 \\
DN-Splatter~\cite{turkulainen2025dnsplatter} & 16.24 & 18.35 & 0$^\dagger$ & 2.56 & 18.26 & 14.64 & 0$^\dagger$ & 0.66 & 18.66 & 10.30 & 3$^\dagger$ & 4.60 \\
\midrule
3DGS\,+ ours & 19.50 & 8.53 & 50 & 3.22 & 20.44 & 9.77 & \textbf{38} & 1.87 & 19.92 & 3.85 & \textbf{61} & 2.17 \\
Opacity L1\,+ ours & 19.20 & \textbf{7.41} & \textbf{38} & 2.57 & 19.98 & \textbf{8.23} & 45 & 2.31 & 19.80 & 3.78 & 69 & 2.60 \\
Floaters No More\,+ ours & 19.65 & 8.58 & 57 & 3.40 & 20.32 & 10.28 & 42 & 2.07 & 20.00 & 3.82 & 62 & 2.17 \\
FSGS\,+ ours & 20.87 & 14.05 & 167 & 4.96 & 21.99 & 12.29 & 89 & 1.29 & 21.52 & 11.00 & 189 & 2.45 \\
DN-Splatter\,+ ours & 16.21 & 18.18 & 0$^\dagger$ & 2.14 & 18.33 & 14.64 & 0$^\dagger$ & 0.54 & 18.46 & 10.56 & 2$^\dagger$ & 3.28 \\
\midrule[\heavyrulewidth]
 & \multicolumn{4}{c}{DL3DV (real)} & \multicolumn{4}{c}{ScanNet (real)} & \multicolumn{4}{c}{3RScan (real)} \\
\cmidrule(lr){2-5} \cmidrule(lr){6-9} \cmidrule(lr){10-13}
 Method & PSNR$\uparrow$ & Dep.$\downarrow$ & Mass$\downarrow$ & Share$\downarrow$ & PSNR$\uparrow$ & Dep.$\downarrow$ & Mass$\downarrow$ & Share$\downarrow$ & PSNR$\uparrow$ & Dep.$\downarrow$ & Mass$\downarrow$ & Share$\downarrow$ \\
\midrule
3DGS~\cite{kerbl3Dgaussians} & 25.33 & 25.08 & 100 & 0.51 & 14.87 & 8.40 & 100 & 7.25 & 14.69 & 24.12 & 100 & 7.34 \\
Opacity L1~\cite{kheradmand20243d} & 25.90 & \textbf{21.74} & 74 & 0.39 & 15.23 & \textbf{6.53} & 35 & 4.89 & 15.03 & 18.92 & 48 & 4.43 \\
Floaters No More~\cite{philip2023floaters} & 25.22 & 25.44 & 85 & 0.48 & 14.93 & 7.64 & 81 & 6.35 & 14.54 & 25.44 & 98 & 6.91 \\
FSGS~\cite{zhu2024fsgs} & 24.77 & 35.12 & 254 & 0.02 & \textbf{15.71} & 9.53 & 72 & 3.17 & 14.81 & 14.90 & 50 & 1.57 \\
DN-Splatter~\cite{turkulainen2025dnsplatter} & 22.76 & 61.98 & 5$^\dagger$ & 6.80 & 14.30 & 15.57 & 3$^\dagger$ & 3.68 & 15.00 & 17.68 & 1$^\dagger$ & 2.89 \\
\midrule
3DGS\,+ ours & 25.38 & 23.85 & 62 & 0.41 & 15.12 & 6.71 & 34 & 3.47 & 15.08 & 15.75 & 57 & 4.47 \\
Opacity L1\,+ ours & \textbf{26.06} & 22.57 & \textbf{53} & 0.35 & 15.22 & 6.67 & \textbf{18} & 2.44 & 15.15 & 16.47 & \textbf{35} & 2.80 \\
Floaters No More\,+ ours & 25.30 & 24.48 & 62 & 0.50 & 15.10 & 7.23 & 35 & 3.57 & \textbf{15.19} & 14.99 & 57 & 4.49 \\
FSGS\,+ ours & 24.61 & 35.81 & 222 & 0.01 & 15.69 & 9.11 & 45 & 2.82 & 14.81 & \textbf{13.47} & \textbf{35} & 1.46 \\
DN-Splatter\,+ ours & 22.89 & 62.51 & 5$^\dagger$ & 7.55 & 14.38 & 15.01 & 3$^\dagger$ & 3.73 & 15.05 & 17.24 & 2$^\dagger$ & 3.51 \\
  \bottomrule
  \end{tabular}
  \caption{\textbf{Floater removal with predicted shadows}, 20 training views. Our term on predicted shadow maps, alone (+ ours) and added to existing methods. Dep.: median depth error (cm). Floaters are Gaussians in free space $\geq$10\,cm from any surface; Mass: their opacity-weighted volume, \% of 3DGS (our primary metric); Share: the same mass as \% of the model's own total Gaussian mass. 
  $^\dagger$Its scale loss flattens the Gaussians, so their total mass is only 2.3\% of that of 3DGS on average; its absolute mass is not comparable (not bolded), and we compare it by Share. Share is never bolded: a model can lower it by adding mass on surfaces, so Mass is the primary metric. 
  }
  \label{tab:main}
\end{table*}

\subsection{Settings}
\label{sec:settings}

\noindent\textbf{Benchmarks.}
We evaluate on six indoor benchmarks, 32 scenes in total, three simulated and three real. The simulated rooms come with
exact geometry. \emph{iTHOR}
(4 rooms)~\cite{kolve2017ai2thor} is not in the predictor's training set but shares the ProcTHOR asset library;
\emph{ReplicaCAD} (4 rooms)~\cite{szot2021habitat} is built from an asset library the predictor has never seen. Both are
ray-traced with a single lamp below the ceiling, so their ground-truth shadows are known. \emph{HM3D} (6 rooms) consists
of scanned real houses~\cite{ramakrishnan2021hm3d} with real textures. The capture lighting is baked into the textures, so we render the rooms unlit:
their appearance is real, but there are no ground-truth shadows. The real benchmarks are six indoor scenes each from
\emph{DL3DV}~\cite{ling2024dl3dv}, \emph{ScanNet}~\cite{dai2017scannet} and \emph{3RScan}~\cite{wald2019rio}. Every
method is trained on 20 evenly spaced views of each scene, a regime in which floaters are common (denser views in
\cref{sec:supp_results}); scenes, splits and reference geometry are in \cref{sec:supp_bench}.

\noindent\textbf{Base methods.}
We add the term to five base methods and compare each with and without it: plain 3DGS~\cite{kerbl3Dgaussians};
\emph{Opacity L1}, the opacity sparsity regularizer of 3DGS-MCMC~\cite{kheradmand20243d}; \emph{Floaters No
More}~\cite{philip2023floaters}, a dedicated floater-removal method that rescales near-camera gradients;
\emph{FSGS}~\cite{zhu2024fsgs}, a few-view method with pseudo views and a monocular depth prior; and
\emph{DN-Splatter}~\cite{turkulainen2025dnsplatter}, which adds monocular depth (ZoeDepth~\cite{bhat2023zoedepth}) and
normal (DSINE~\cite{bae2024dsine}) priors. Each pair shares the training views, the initialization and the random seed.
Our term always uses the same settings (\cref{tab:supp_hparams}) and, except in analysis studies of \cref{sec:rq1}, the predicted shadow maps
and light: no method receives ground-truth shadows or lights.

\noindent\textbf{Metrics.}
We report PSNR on the held-out views and the median absolute depth error (Dep., cm) of the rendered depth against the
reference geometry. Our primary floater metric is the \emph{floater mass}. A floater is a Gaussian in free space, at least
10\,cm from any reference surface. Its mass is its opacity times its ellipsoid volume, so a large hazy ghost counts more
than a speck, and the floater mass of a model is the sum over its floaters. We report it as a percentage of the 3DGS model
of the same scene (Mass), averaged over scenes. Because it is an absolute quantity, a method cannot lower it by adding
Gaussians on the surfaces. We also report \emph{Share}, the floater mass divided by the model's own total mass, which is
needed only for DN-Splatter (\cref{sec:rq4}).

\subsection{Research questions}
\label{sec:rqs}
Our experiments answer four questions, each building on the previous one.

\noindent\textbf{RQ1: Is shadow a useful supervision signal?} With ground-truth shadows and lights, how much does the
term improve 3DGS, and is the gain due to the shadows or to the light alone (\cref{sec:rq1})?

\noindent\textbf{RQ2: Can shadows be predicted, learning from a simulator only?} How accurate are the predicted
shadow maps and lights on unseen rooms or assets (\cref{sec:rq2})?

\noindent\textbf{RQ3: Do predicted shadows help 3DGS optimization?} This is the core question: does the term, fed only
by the predictor, remove floaters and improve geometry on simulated and real scenes without costing appearance
(\cref{sec:rq3})?

\noindent\textbf{RQ4: Is the term plug-and-play?} Does it improve methods that already target floaters, i.e., is its gain
complementary to theirs (\cref{sec:rq4})?

\begin{table}[t]
  \centering
  \small
  \setlength{\tabcolsep}{3pt}
  \resizebox{\columnwidth}{!}{%
  \begin{tabular}{lcccccc}
  \toprule
 & \multicolumn{3}{c}{iTHOR, 20 views} & \multicolumn{3}{c}{iTHOR, 150 views} \\
\cmidrule(lr){2-4} \cmidrule(lr){5-7}
 Method & PSNR$\uparrow$ & Dep.$\downarrow$ & Mass$\downarrow$ & PSNR$\uparrow$ & Dep.$\downarrow$ & Mass$\downarrow$ \\
\midrule
None (3DGS) & 19.82 & 11.18 & 100 & 33.64 & 6.23 & 100 \\
All shadowed & 19.83 & 11.61 & 90 & \textbf{33.71} & 5.99 & 112 \\
All lit & 19.15 & 8.32 & 47 & 32.67 & 5.13 & 43 \\
\midrule
Ground truth & 19.86 & 7.90 & 49 & 33.63 & 4.90 & 31 \\
GT, 10\% perturbed & 19.85 & \textbf{7.85} & \textbf{43} & 33.63 & 4.98 & \textbf{30} \\
GT, 20\% perturbed & 19.84 & 8.01 & 48 & 33.65 & 4.92 & 36 \\
GT, 30\% perturbed & \textbf{19.88} & 7.98 & 49 & 33.68 & \textbf{4.85} & 37 \\
Predicted & 19.50 & 8.53 & 50 & 33.27 & 5.06 & 38 \\
Predicted, + conf.\ weight & 19.70 & 8.32 & 54 & 33.34 & 5.08 & 52 \\
  \bottomrule
  \end{tabular}}
  \caption{\textbf{Shadow source} for the term on 3DGS, iTHOR rooms. Perturbed: a fraction of shadow pixels flipped to lit and the same fraction of lit pixels covered by false shadows. All shadowed makes the one-sided term vanish; all lit keeps only light-path carving. Columns as in \cref{tab:main}.}
  \label{tab:shadowsrc}
\end{table}

\subsection{Shadow is vital supervision}
\label{sec:rq1}

We first give the term ground-truth shadow maps and the true lamp on the iTHOR rooms (\cref{tab:shadowsrc}). With 20
training views it halves the floater mass of 3DGS (49) and lowers the depth error by 29\% (from 11.18 to 7.90\,cm), while
PSNR is unchanged (19.86 vs.\ 19.82). With 150 views, where 3DGS is already supposed to be accurate, it still removes 69\% of the floater
mass and 21\% of the depth error at equal PSNR. Shadows are thus a strong supervision signal for geometry, and one that
does not compete with the photometric loss.

Two controls show where the signal comes from. When every pixel is labeled shadowed, the one-sided term has nothing to
act on, and the model stays at the level of 3DGS (90 at 20 views and 112 at 150 views, within the seed-to-seed
variation of 3DGS itself). When every pixel is labeled lit, the
term removes as many floaters as with the true shadows (47), but it also carves at real occluders, whose shadows it
no longer knows: relative to ground-truth shadows, PSNR drops by 0.71\,dB at 20 views and 0.96\,dB at 150 views, and the
depth error rises. The light position alone already locates many floaters; the shadow maps are what tell real occluders
apart from them.

The term is also robust to wrong shadows. Flipping 10--30\% of the shadow pixels to lit, and covering the same fraction
of lit pixels with false shadows, changes the floater mass by at most 6 points and the depth error by at most 0.11\,cm.
The gain does not need exact shadow maps, which makes predicted ones usable.

\begin{figure*}[t]
  \centering
  \includegraphics[width=\textwidth]{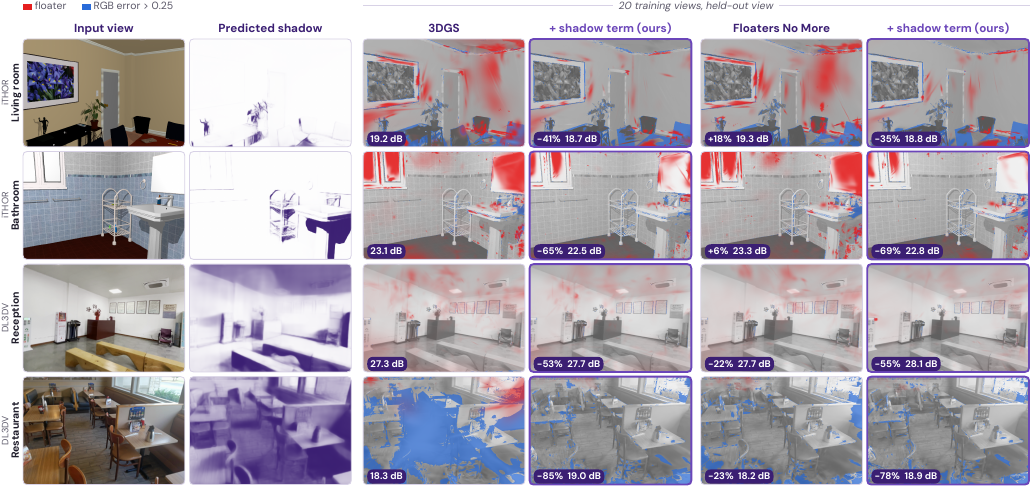}
  \caption{\textbf{Qualitative results} on held-out views (20 training views).
  The shadow term removes floaters both from 3DGS and from Floaters No More.
  Red: floaters (Gaussians more than 10\,cm from the reference surface); Blue: pixels with RGB error
  $\lVert \hat{I}-I \rVert_2 > 0.25$, one threshold for all cells.
  Chips: scene-level floater change vs.\ 3DGS and held-out PSNR.}
  \label{fig:vis}
\end{figure*}

\begin{table}[t]
  \centering
  \small
  \setlength{\tabcolsep}{2.5pt}
  \resizebox{\columnwidth}{!}{%
  \begin{tabular}{lccccccccc}
  \toprule
  & & \multicolumn{5}{c}{Shadow map} & \multicolumn{3}{c}{Light} \\
  \cmidrule(lr){3-7} \cmidrule(lr){8-10}
  Test set & Images & Acc.$\uparrow$ & Prec.$\uparrow$ & Rec.$\uparrow$ & F1$\uparrow$ & IoU$\uparrow$ & Dir.\,($^\circ$)$\downarrow$ & Dist.$\downarrow$ & Pos.\,(m)$\downarrow$ \\
  \midrule
  \multicolumn{10}{l}{\emph{Single images, multi-light houses}} \\
  ProcTHOR test & 4{,}664 & 0.918 & 0.833 & 0.751 & 0.790 & 0.599 & 20.2 & 0.19 & -- \\
  iTHOR test (OOD) & 3{,}509 & 0.874 & 0.777 & 0.651 & 0.708 & 0.514 & 25.2 & 0.23 & -- \\
  \midrule
  \multicolumn{10}{l}{\emph{All views of the 3DGS rooms, one lamp}} \\
  iTHOR, 4 rooms & 920 & 0.937 & 0.913 & 0.642 & 0.754 & 0.536 & 20.9 & -- & 0.31 \\
  ReplicaCAD, 4 (OOD) & 920 & 0.933 & 0.831 & 0.596 & 0.694 & 0.521 & 17.8 & -- & 0.37 \\
  \bottomrule
  \end{tabular}}
  \caption{\textbf{Shadow predictor quality.} Top: single images from unseen ProcTHOR houses (in-domain) and hand-designed iTHOR rooms. Bottom: every view of the rooms used in \cref{tab:main}, where ReplicaCAD's assets were never seen in training. Shadow-map metrics are per pixel (IoU averaged per image). Light: median direction error, median relative distance error of matched lights, and error of the lamp position triangulated from the training views. Shadowed pixels make up 13--24\% of the images.}
  \label{tab:predictor}
\end{table}

\subsection{Prediction can be learned}
\label{sec:rq2}

\cref{tab:predictor} evaluates the predictor. On single images of unseen ProcTHOR houses it reaches a shadow F1 of 0.79,
and 0.71 on the hand-designed iTHOR rooms. It finds the lights to within 20--25$^\circ$ in direction and about 20\% in
distance, although most of them lie outside the image. On every view of the rooms we reconstruct, F1 is 0.75 on iTHOR
and 0.69 on ReplicaCAD, whose assets the predictor has never seen. The lamp triangulated from the training views is off by
0.31\,m and 0.37\,m.

The predicted maps favor precision (0.78--0.91) over recall (0.60--0.75): what the predictor marks as shadow is mostly
shadow, but it misses 25--40\% of the true shadow pixels. For the one-sided term these misses are the harmful error,
since a missed shadow becomes a lit label behind a real occluder. They are of the magnitude that the perturbation study of
\cref{sec:rq1} shows the term tolerates. Accordingly, with predicted instead of ground-truth shadows the term keeps nearly
all of its floater removal on iTHOR (50 vs.\ 49 at 20 views, 38 vs.\ 31 at 150 views) and most of its depth gain, at a
cost of 0.36\,dB PSNR (\cref{tab:shadowsrc}).

\cref{fig:vis,fig:vis_appendix} show predicted shadow maps of held-out views (second column). On the simulated rooms
they are sharp and follow the cast shadows of furniture and plants. On the real DL3DV photographs, lit by windows and
several lamps, they are soft and broad, marking the regions under furniture and away from the windows as shadowed.

\begin{table*}[t]
  \centering
  \footnotesize
  \setlength{\tabcolsep}{3.5pt}
  \begin{tabular}{lcccccccccccc}
  \toprule
 & \multicolumn{4}{c}{iTHOR (sim.)} & \multicolumn{4}{c}{Replica (sim., OOD)} & \multicolumn{4}{c}{HM3D (sim., real textures)} \\
\cmidrule(lr){2-5} \cmidrule(lr){6-9} \cmidrule(lr){10-13}
 Base method & Mass & $n_\downarrow$ & Dep. & PSNR & Mass & $n_\downarrow$ & Dep. & PSNR & Mass & $n_\downarrow$ & Dep. & PSNR \\
\midrule
3DGS~\cite{kerbl3Dgaussians} & $-$50 & 4/4 & $-$24 & $-$0.32 & $-$62 & 4/4 & $-$45 & +0.33 & $-$39 & 6/6 & +2 & $-$0.48 \\
Opacity L1~\cite{kheradmand20243d} & $-$51 & 4/4 & $-$15 & $-$0.29 & $-$50 & 4/4 & $-$18 & $-$0.10 & $-$19 & 4/6 & +12 & $-$0.22 \\
Floaters No More~\cite{philip2023floaters} & $-$48 & 4/4 & $-$19 & $-$0.28 & $-$51 & 4/4 & $-$38 & +0.17 & $-$39 & 6/6 & +2 & $-$0.44 \\
FSGS~\cite{zhu2024fsgs} & $-$5 & 3/4 & $-$22 & $-$0.12 & $-$31 & 4/4 & $-$29 & $-$0.23 & $-$13 & 5/6 & $-$7 & $-$0.41 \\
DN-Splatter~\cite{turkulainen2025dnsplatter} & $-$3 & 3/4 & $-$1 & $-$0.03 & $-$6 & 2/4 & 0 & +0.07 & $-$26 & 5/6 & +3 & $-$0.20 \\
\midrule[\heavyrulewidth]
 & \multicolumn{4}{c}{DL3DV (real)} & \multicolumn{4}{c}{ScanNet (real)} & \multicolumn{4}{c}{3RScan (real)} \\
\cmidrule(lr){2-5} \cmidrule(lr){6-9} \cmidrule(lr){10-13}
 Base method & Mass & $n_\downarrow$ & Dep. & PSNR & Mass & $n_\downarrow$ & Dep. & PSNR & Mass & $n_\downarrow$ & Dep. & PSNR \\
\midrule
3DGS~\cite{kerbl3Dgaussians} & $-$38 & 6/6 & $-$5 & +0.05 & $-$66 & 6/6 & $-$20 & +0.25 & $-$43 & 6/6 & $-$35 & +0.39 \\
Opacity L1~\cite{kheradmand20243d} & $-$29 & 6/6 & +4 & +0.16 & $-$50 & 6/6 & +2 & $-$0.01 & $-$30 & 6/6 & $-$13 & +0.12 \\
Floaters No More~\cite{philip2023floaters} & $-$29 & 4/6 & $-$4 & +0.08 & $-$59 & 6/6 & $-$5 & +0.17 & $-$43 & 6/6 & $-$41 & +0.65 \\
FSGS~\cite{zhu2024fsgs} & $-$25 & 5/6 & +2 & $-$0.15 & $-$33 & 6/6 & $-$4 & $-$0.02 & $-$27 & 6/6 & $-$10 & 0.00 \\
DN-Splatter~\cite{turkulainen2025dnsplatter} & $-$5 & 4/6 & +1 & +0.13 & $-$8 & 5/6 & $-$4 & +0.08 & +8 & 3/6 & $-$3 & +0.05 \\
  \bottomrule
  \end{tabular}
  \caption{\textbf{Change from adding the term} to each base method (20 views, predicted shadows, same-seed pairs). Mass: mean over scenes of the per-scene ratio of floater mass with and without the term, minus 100 (\%); $n_\downarrow$: scenes in which it drops. For DN-Splatter this within-scene ratio is meaningful although its Mass in \cref{tab:main} is not. Dep.: relative change of the mean depth error (\%). PSNR: change in dB.}
  \label{tab:supp_plugin}
\end{table*}

\subsection{The system yields improvement}
\label{sec:rq3}

\cref{tab:main} gives the main result. With predicted shadows only, the term lowers the floater mass of 3DGS in all 32
scenes, by 50\% on average over the six benchmarks, from 38\% on DL3DV to 66\% on ScanNet. It lowers the depth error by
21\% on average and in 26 of the 32 scenes, by up to 45\% on ReplicaCAD and 35\% on 3RScan. PSNR changes by $+0.04$\,dB
on average and by less than 0.5\,dB on every benchmark. The three real benchmarks are far from the predictor's simulated
training data, yet the gains there (38--66\% of the floater mass) are as large as on the simulated ones.

Plain 3DGS with our term also compares well with the existing methods on their own. It has less floater mass than
Floaters No More, the dedicated floater remover, on all six benchmarks, and less than Opacity L1 on five of them (the
exception is 3RScan, 57 vs.\ 48). FSGS reaches the best PSNR on four benchmarks with its pseudo views, but it adds
floaters on the simulated rooms and on DL3DV (Mass 111--254). Opacity L1 has the best depth on three benchmarks.

HM3D is the hardest case for the term. It still removes floaters in all six rooms (39\% on average), but the depth error
does not improve (3.85 vs.\ 3.76\,cm) and PSNR drops by 0.48\,dB, the largest cost on any benchmark; in one bedroom the term removes 74\% of the
floater mass but costs 1.02\,dB. HM3D's textures carry
the light of the real capture, usually from several windows and lamps, whereas the term uses a single light, triangulated
here at window height. Pixels lit by another source but shadowed from our light count as lit, and the term likely carves
at the geometry that shadows them (\cref{sec:limitations}).

In short, shadows from a predictor that never saw a real image suffice to supervise 3DGS: the term removes
floaters in every scene and reduces the depth error in most, at unchanged average PSNR, on real photographs as on
simulated rooms. Its main weakness is light from many sources, which a single light cannot model.

\subsection{A plug-and-play term}
\label{sec:rq4}

The bottom rows of each block in \cref{tab:main} add the term, unchanged, to the existing methods. On Opacity L1,
Floaters No More and FSGS it removes a further 35\% of their floater mass on average over the 18 method--benchmark pairs,
up to 59\% (Floaters No More on ScanNet), and it lowers the floater mass in 89 of their 96 scenes. The gain is largest on
Floaters No More (45\% on average) and Opacity L1 (38\%), and smallest on FSGS (22\%). PSNR changes by $-0.05$\,dB on
average. On every benchmark the lowest floater mass is reached with our term, most often on top of Opacity L1, which
also has the best depth on iTHOR and ReplicaCAD.

DN-Splatter is not a floater remover; it tests whether the term still helps on top of strong depth and normal
priors. Its scale loss flattens every Gaussian (total mass 2.3\% of that of 3DGS), so we compare it by Share. The
term lowers DN-Splatter's floater mass in 22 of the 32 scenes. The mean Share drops by 16--29\% on the simulated
benchmarks and rises by 1--21\% on the real ones, where DN-Splatter's monocular depth prior dominates its geometry: on
DL3DV its depth error is 62\,cm, against 25\,cm for 3DGS. PSNR changes by at most 0.2\,dB. The term thus helps a strong
prior-based method in about two thirds of the scenes but cannot correct its depth prior.

\cref{tab:supp_plugin} breaks the change down by base method and benchmark. On 3DGS, Opacity L1 and Floaters No More
the term lowers the floater mass on every benchmark, by 19--66\%, and in 92 of their 96 scenes; on FSGS the gain is
smallest on iTHOR ($-$5\%) and HM3D ($-$13\%). PSNR changes by less than 0.5\,dB in 29 of the 30 cells.
The gain thus hinges on neither a particular base method nor a particular benchmark, showing generalization.

The term is not limited to sparse views. With 150 training views on iTHOR and 60 on DL3DV (\cref{tab:main_dense}), it
still removes 62\% and 24\% of the floater mass of 3DGS, with PSNR within 0.4\,dB. It also remains complementary to
Opacity L1 at these densities (Mass 41 vs.\ 84 on iTHOR and 57 vs.\ 91 on DL3DV). The exception is Floaters No More at
60 views on DL3DV, where it brings no gain (101 vs.\ 100).

Taken together, these results suggest that the term opens a direction of improvement largely orthogonal to existing
methods. The methods above constrain the Gaussians through the training images, through depth predicted from them, or
through sparsity; the term constrains them through the light, which none of them uses. As it needs only the opacities
that every 3DGS variant has and a shadow map, it may benefit a broad range of methods beyond those tested.

\begin{table}[t]
  \centering
  \small
  \setlength{\tabcolsep}{3pt}
  \resizebox{\columnwidth}{!}{%
  \begin{tabular}{lcccccc}
  \toprule
 & \multicolumn{3}{c}{iTHOR, 20 views (sim.)} & \multicolumn{3}{c}{DL3DV, 20 views (real)} \\
\cmidrule(lr){2-4} \cmidrule(lr){5-7}
 Method & PSNR$\uparrow$ & Dep.$\downarrow$ & Mass$\downarrow$ & PSNR$\uparrow$ & Dep.$\downarrow$ & Mass$\downarrow$ \\
\midrule
3DGS (no shadow term) & \textbf{19.82} & 11.18 & 100 & 25.33 & 25.08 & 100 \\
\midrule
Ours (full) & 19.50 & 8.53 & 50 & 25.38 & 23.85 & 62 \\
\quad two-sided loss & 19.51 & 10.58 & 65 & 24.62 & 27.44 & 71 \\
\quad w/o adaptive bias & 19.22 & 9.08 & \textbf{32} & 25.49 & 25.69 & \textbf{32} \\
\quad w/o shadow dilation & 19.59 & 8.65 & 57 & \textbf{25.60} & \textbf{23.11} & 52 \\
\quad + light optimization & 19.30 & 8.72 & 49 & 25.57 & 24.12 & 62 \\
\quad + confidence weight & 19.70 & \textbf{8.32} & 54 & 25.24 & 23.17 & 67 \\
\quad w/o shadows (all lit) & 19.15 & \textbf{8.32} & 47 & 25.37 & 25.27 & 33 \\
  \bottomrule
  \end{tabular}}
  \caption{\textbf{Ablation} of the shadow term on 3DGS with predicted shadows (20 views). Each row changes one design choice of the full model. Columns as in \cref{tab:main}.}
  \label{tab:ablation}
\end{table}

\subsection{Ablation studies}
\label{sec:ablation}

\cref{tab:ablation} changes one design choice at a time.

\noindent\textbf{One-sided loss.}
A symmetric loss, which also asks shadowed pixels to be shadowed, is worse on every metric on DL3DV: it removes fewer
floaters (71 vs.\ 62), raises the depth error above that of 3DGS (27.44 vs.\ 25.08\,cm) and costs 0.76\,dB. Real shadows
are often cast by objects that the reconstruction does not contain, and the symmetric loss builds Gaussians to cast them.
On iTHOR, where every occluder is inside the room, it is merely weaker.

\noindent\textbf{Shadows on real scenes.}
Without shadow information (all pixels lit), the term removes about twice as many floaters on DL3DV (33 vs.\ 62), but its
depth error rises above that of 3DGS (25.27 vs.\ 25.08\,cm): it also carves through real walls and furniture, which the
predicted shadows protect: in the DL3DV coffee shop the render sees through 37\% of the real surface
with all pixels lit and 19\% with predicted shadows (\cref{fig:vis_appendix}). On iTHOR it costs 0.35\,dB
PSNR. The floater metric alone would favor the all-lit variant, which removes Gaussians indiscriminately, floaters
included; the predicted shadows keep the term from doing so.

\noindent\textbf{Self-shadowing bias.}
With a fixed instead of an adaptive bias, still-fuzzy surfaces shadow their own front and are carved: more mass
is removed (32 on both), but the depth error rises on both (9.08 vs.\ 8.53\,cm and 25.69 vs.\ 23.85\,cm) and PSNR
drops on iTHOR.

\noindent\textbf{Dilation and light optimization.}
Shadow dilation lowers the floater mass on iTHOR (50 vs.\ 57) and is slightly worse on DL3DV on all three metrics. Optimizing the light jointly does not help, so we keep it fixed.

\noindent\textbf{Confidence weighting.}
Weighting each surface point by the predictor's confidence lowers floater removal on both benchmarks (54 vs.\ 50 and 67
vs.\ 62) and at 150 views (\cref{tab:shadowsrc}). The confidence does identify wrong lit labels (AUROC 0.92 on iTHOR),
but these are rare (5\% of lit predictions), and the weighting mostly down-weights correct lit points next to
shadow boundaries, which constrain the free space by the occluder where floaters sit (\cref{sec:supp_conf}).

\section{Discussions}
\label{sec:conclusion}

We have shown that shadows supervise the geometry of 3D Gaussian Splatting. The principle is simple: a pixel that the
image shows as lit sees the light, so no opaque material may stand between its surface point and the light. A single one-sided loss
term built on this principle halves the floater mass of 3DGS with ground-truth shadows and often tolerates up to 30\% wrong
shadow pixels. It does so just as well with shadows and lights predicted by a network trained only on easily acquired data from simulated houses,
which transfers to real photographs without fine-tuning: over three simulated and three real benchmarks the term removes
50\% of the floater mass of 3DGS and 21\% of its depth error on average, at unchanged PSNR. As a mere loss
term, it combines with existing methods; added to them, including a dedicated floater remover, it removes a further 35\%.

\noindent\textbf{Limitations.}
\label{sec:limitations}
The term uses one point light per scene, the best-supported one. In rooms lit by several windows and lamps, a pixel
lit by another source but shadowed from our light is treated as lit, so the term can carve at real geometry. This most
likely explains its cost of 0.2--0.5\,dB PSNR on HM3D, whose textures carry multi-source capture lighting; supervising each
predicted light with its own shadow map is the natural extension. The term can only remove opacity, so it never adds missing geometry, and
in rooms without a dominant light it has little to work with. Missed shadows of the predictor are lit labels behind real occluders; the term tolerates them at the rate we
measured (\cref{sec:rq1,sec:rq2}).
Finally, on methods dominated by a monocular depth prior,
such as DN-Splatter on real scenes, the term removes floaters but cannot correct the prior's errors.

\noindent\textbf{Discussions.} 
This work is a proof of concept that a physical cue far from the photometric loss, the shadows cast by the
lights of a scene, can supervise 3D geometry. That such cues carry 3D information is long established in computer vision,
but they receive less attention now that much of the field scales up 2D models trained on images. Scaling has been
remarkably successful, and large models increasingly show an understanding of 3D structure and of the physical
world~\cite{zhang2026unexpected,wang2026dexagent,liu2026flowbench,kotar2025world}. However, we believe that integrating 3D priors
deserves study alongside scaling, and ideally before it. When the training objective does not constrain the 3D structure,
a model may fit its data with representations that are not physically consistent, much as 3DGS fits its training views
with floaters. Priors derived from physics, such as the fact that a lit surface sees its light, offer one possible paradigm to constrain
them.

\section*{AI Usage}
An LLM (Claude Opus 5.5) plays an important role in this research. The division of labor between author and LLM is: The author proposes the idea, makes the design choices, decides for experiments, verifies the results, formulates the conclusions and drafts and finalizes the paper. The LLM Agent implements the code, runs experiments, formulates reports about experiments, and prepares visual materials, and drafts and polishes text. The author takes full academic responsibility for the paper.

{
    \small
    \bibliographystyle{ieeenat_fullname}
    \bibliography{main}
}

\newpage
\twocolumn[{%
  \begin{center}
    {\Large\bfseries Patronus: Lighting as Geometric Supervision for 3D Gaussian Splatting}\\[0.5em]
    {\large Supplementary Material}
  \end{center}
  \vspace{1em}
}]
\appendix

\section{Implementation details}
\label{sec:supp_impl}

\noindent\textbf{3DGS backbone.}
All methods except FSGS run in one trainer built on gsplat~\cite{ye2024gsplat} (version 1.5.3, default densification
strategy) with the RGB loss of 3DGS~\cite{kerbl3Dgaussians} ($0.8\,\mathcal{L}_1 + 0.2\,\mathcal{L}_{\text{D-SSIM}}$),
spherical harmonics of degree 3 and 30K iterations. The training views are $N$ evenly spaced views of each capture
($N{=}20$ unless stated otherwise); every compared pair of methods shares the views, the initialization and the random
seed (0). On the simulated rooms the initial point cloud mimics structure from motion: 100K points back-projected from
the training-view depth with 2\,cm noise and 5\% outliers. On DL3DV it is the COLMAP point cloud of the capture, and on
ScanNet and 3RScan the back-projected sensor depth of the training views only.

\noindent\textbf{Patronus.}
\cref{tab:supp_hparams} lists the settings of the term; they are the same for every scene and every base method. The
light is a point light at the position triangulated by the predictor and is not optimized (optimizing it jointly gives no
gain, \cref{tab:ablation}). The term is evaluated on every fourth iteration on 16{,}384 random pixels of the current
training view, and each cube-map face is rendered and back-propagated separately to bound memory.

\begin{table}[h]
  \centering
  \small
  \begin{tabular}{lc}
    \toprule
    Setting & Value \\
    \midrule
    Weight $\lambda$ & 0.5 \\
    RGB-only warm-up & 3K iterations \\
    Frequency & every 4 iterations \\
    Pixels per evaluation $|\mathcal{U}|$ & 16{,}384 \\
    Light cube map & $6 \times 512^2$ \\
    Opacity slices $K$ & 64 \\
    Fixed bias $b_0$ & 3\,cm \\
    Adaptive bias $\kappa$ & 2 \\
    Shadow-map dilation & 2\,px \\
    Surface threshold on $A(u)$ & 0.5 \\
    \bottomrule
  \end{tabular}
  \caption{\textbf{Settings of the shadow term}, shared by all scenes and base methods.}
  \label{tab:supp_hparams}
\end{table}

\noindent\textbf{Base methods.}
\emph{Opacity L1} adds $\lambda_o \sum_k \alpha_k$ to the loss, as in 3DGS-MCMC~\cite{kheradmand20243d}, with
$\lambda_o{=}0.001$ (0.003 on iTHOR at 150 views, the best value of a sweep). \emph{Floaters No More}~\cite{philip2023floaters}
scales the gradient of each Gaussian by $\min(1, (z/z_0)^2)$, where $z$ is its depth in the current view and $z_0{=}1$\,m.
\emph{FSGS}~\cite{zhu2024fsgs} runs in the authors' code with its published 10K-iteration schedule and monocular depth
loss; we feed it our cameras and initialization, generate its pseudo views by interpolating between random pairs of
training cameras, and add the term with a 1K-iteration warm-up, evaluated every second iteration.
\emph{DN-Splatter}~\cite{turkulainen2025dnsplatter} is re-implemented in our trainer following the official code
(edge-aware log-L1 depth loss, L1 and total-variation losses on rendered normals, and the loss on each Gaussian's smallest
scale, with the official weights). Since every other method uses RGB only, we use DN-Splatter's monocular variant:
ZoeDepth~\cite{bhat2023zoedepth} depth, aligned per view to the initial points by a robust scale and shift, and
DSINE~\cite{bae2024dsine} normals.

\begin{figure*}[t]
  \centering
  \includegraphics[width=\textwidth]{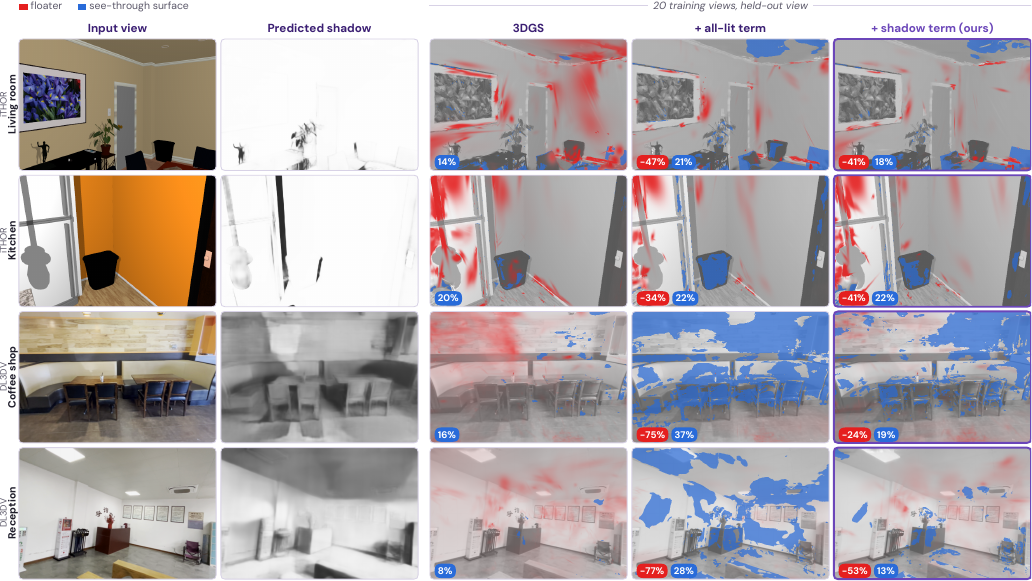}
  \caption{\textbf{Shadows act as a brake on carving.} Held-out views at 20 training views.
  \textcolor[rgb]{0.90,0.12,0.12}{Red}: floaters; \textcolor[rgb]{0.16,0.42,0.85}{Blue}: surfaces the render sees through (more than 10\,cm behind the reference, or empty).
  With all-lit shadow maps the term removes as many or more floaters in most scenes but, on real scenes, also carves through real
  surfaces; predicted shadows keep them.
  Chips: scene-level floater change vs.\ 3DGS and the share of surface seen through.}
  \label{fig:vis_appendix}
\end{figure*}

\section{Shadow predictor and training data}
\label{sec:supp_data}

\noindent\textbf{Rendering.}
Training images come from the 10K ProcTHOR houses~\cite{deitke2022procthor}. In each house we segment the rooms, draw up
to two rooms of different types, and place cameras inside them at 1.0--1.7\,m height, looking inward, outward, along the
walls or at nearby objects, with a 55--80$^\circ$ field of view. Each camera gets several lighting setups of one to six
lights (half point, half area, on the ceiling or at mid height, 2700--6500\,K), with one dominant light and the others
log-uniform in power. RGB images are path-traced with SAPIEN~\cite{xiang2020sapien} and denoised.

\noindent\textbf{Shadow labels.}
The shadow label of a pixel is the fraction of a light's direct illumination that is blocked at the surface point the
pixel sees,
\begin{equation}
  S(u) = 1 - \frac{\max(0, \mathbf{n}\cdot\mathbf{l})\,V(\mathbf{x}_u)}{\max(0, \mathbf{n}\cdot\mathbf{l})},
\end{equation}
with the geometric normal $\mathbf{n}$, the direction $\mathbf{l}$ to the light and an exact shadow-ray visibility $V$
computed by ray casting against the scene mesh (area lights are sampled). Using a white material and the geometric
normal keeps the label purely geometric: a dark but lit object is not labeled as shadow. Pixels facing away from the
light ($\mathbf{n}\cdot\mathbf{l}\le 0$) are labeled shadowed. Every image stores one label per light.

\noindent\textbf{Splits.}
Training uses 411{,}184 images of the 10{,}000 ProcTHOR training houses. The ProcTHOR validation and test houses (1{,}000
each, 23{,}190 and 23{,}318 images) and 147 iTHOR rooms (3{,}509 images) are held out; iTHOR is used only for testing.

\noindent\textbf{Architecture and training.}
The encoder is DINOv3 ViT-B/16~\cite{simeoni2025dinov3} at $512^2$ input. The pixel decoder fuses blocks 3, 6, 9 and 12
top-down and upsamples to stride 2 with a shallow RGB stem for edges, giving 64-dimensional embeddings at $256^2$. The
light decoder has six queries and six pre-norm transformer decoder layers of width 256, with deep supervision. Each query
predicts a brightness $b_k$, a unit direction and a log distance in the camera frame (most lights lie outside the image),
a point-or-area logit with extents and normal, and an embedding $\mathbf{e}_k$; its shadow map is
$\sigma(\mathbf{e}_k^\top \mathbf{F})$ for pixel embeddings $\mathbf{F}$, and the combined map is
$\sum_k b_k S_k / \sum_k b_k$. Predictions are matched to the lights by the Hungarian algorithm on direction, distance,
brightness and mask costs; the losses are direction, log distance, brightness (unmatched queries toward zero), binary
cross-entropy and Dice on each matched map, and binary cross-entropy on the combined map. We train for 80K iterations with
AdamW (weight decay 0.05), learning rate $3\times10^{-4}$ for the decoders and $3\times10^{-5}$ for the encoder with
layer-wise decay 0.8, 2K warm-up iterations and cosine decay, in bfloat16 precision.

\noindent\textbf{From views to a scene light.}
For a capture, every query with $b_k>0.5$ in every training view gives a ray from the camera center. We find the most
supported light by RANSAC on pairs of rays from different views (inlier threshold $8^\circ$, in front of both cameras,
supported by at least three views), refine it by weighted least squares, and use it as the point light of the term.

\begin{table*}[t]
  \centering
  \small
  \setlength{\tabcolsep}{4pt}
  \begin{tabular}{lcccccc}
  \toprule
 & \multicolumn{3}{c}{iTHOR, 150 views (sim.)} & \multicolumn{3}{c}{DL3DV, 60 views (real)} \\
\cmidrule(lr){2-4} \cmidrule(lr){5-7}
 Method & PSNR$\uparrow$ & Dep.$\downarrow$ & Mass$\downarrow$ & PSNR$\uparrow$ & Dep.$\downarrow$ & Mass$\downarrow$ \\
\midrule
3DGS~\cite{kerbl3Dgaussians} & 33.64 & 6.23 & 100 & 30.68 & 13.44 & 100 \\
Opacity L1~\cite{kheradmand20243d} & \textbf{34.19} & 5.08 & 84 & \textbf{30.99} & \textbf{12.02} & 91 \\
Floaters No More~\cite{philip2023floaters} & 33.68 & 6.18 & 96 & 30.67 & 14.03 & 100 \\
FSGS~\cite{zhu2024fsgs} & -- & -- & -- & 27.75 & 23.85 & 454 \\
\midrule
3DGS\,+ shadow term (ours) & 33.27 & 5.06 & \textbf{38} & 30.70 & 13.13 & 76 \\
Opacity L1\,+ shadow term (ours) & 33.92 & \textbf{4.57} & 41 & 30.97 & 13.14 & \textbf{57} \\
Floaters No More\,+ shadow term (ours) & 33.13 & 5.11 & 41 & 30.71 & 13.78 & 101 \\
FSGS\,+ shadow term (ours) & -- & -- & -- & 27.80 & 25.00 & 343 \\
  \bottomrule
  \end{tabular}
  \caption{\textbf{Floater removal with denser views}, as in \cref{tab:main}. Opacity L1 uses $\lambda{=}0.003$ on iTHOR and $0.001$ on DL3DV; FSGS was not run at 150 views.}
  \label{tab:main_dense}
\end{table*}

\section{Benchmarks and metrics}
\label{sec:supp_bench}

\noindent\textbf{Scenes.}
\emph{iTHOR}~\cite{kolve2017ai2thor}: four rooms (kitchen, living room, bedroom, bathroom), simulated with an exact ray
caster, with a point lamp below the ceiling, 150 training candidates, 50 test views on a loop and 30 close-up views.
iTHOR is not in the predictor's training set but shares ProcTHOR's asset library. \emph{ReplicaCAD}~\cite{szot2021habitat}:
four rooms built from a different asset library, rendered the same way; it is out of distribution for the predictor.
\emph{HM3D}~\cite{ramakrishnan2021hm3d}: six rooms (two living rooms, two kitchens, two bedrooms) from six houses of the
HM3D v0.2 validation split, segmented with the HM3D semantic annotation~\cite{yadav2023hm3dsem}. We use the camera rig
of ReplicaCAD (150 training candidates, 50 test views and 30 close-up views at 1.0--1.6\,m height, $512^2$, 60$^\circ$
field of view) and reject views in which less than 98\% of the rays hit the scanned mesh; one bedroom with a holey scan
keeps 135 training and 49 test views. The textures of the scans bake in the light of the real capture, so we render the
views unlit (the color is the texture), and there are no ground-truth shadows. The predictor triangulates a light in
each room at 1.1--1.5\,m above the floor, at window height, supported by 13--45 of the 150 candidate views.
\emph{DL3DV}~\cite{ling2024dl3dv}: six indoor scenes (restaurant, coffee shop, classroom, dental office, lobby, reception);
every eighth frame is a test view. \emph{ScanNet}~\cite{dai2017scannet}: six scenes (0000, 0002, 0331, 0404, 0465,
0646), every hundredth frame. \emph{3RScan}~\cite{wald2019rio}: six reference scans (bedroom, living room, kitchen,
living and dining room, kitchen and dining room, office), the sharpest frame of each of 60 chunks. On ScanNet and
3RScan, test views must be at least 70\% covered by the training views.

\noindent\textbf{Reference geometry.}
Simulated rooms, including the HM3D scans that we render, use their exact mesh. ScanNet and 3RScan use the scanned mesh, which agrees with the sensor depth to
about 1\,cm. DL3DV has no scan; we reconstruct each scene with 3DGS from all of its training views and use its rendered
depth and surface as pseudo ground truth, at the metric scale implied by the predicted light distance. Depth and floater
metrics on DL3DV are therefore relative to this dense reconstruction.

\noindent\textbf{Metrics.}
\emph{PSNR} is the mean over test views; on ScanNet and 3RScan it is computed only on pixels seen by some training view.
\emph{Depth} is the mean over test views of the median absolute depth error inside the region of interest, on pixels with
accumulated opacity above 0.5. \emph{Floaters} are Gaussians farther than 10\,cm from the reference surface that lie in
free space in front of a reference surface in some training or test view. Their \emph{mass} is $\sum_k \alpha_k V_k$ with the
ellipsoid volume $V_k$, reported as a percentage of the 3DGS model of the same scene and averaged over scenes; weighting by
volume keeps many tiny Gaussians from dominating and counts large hazy ghosts. \emph{Share} divides the same mass by the
model's own total mass. Because a model can lower its share by adding mass on surfaces, mass is the primary metric; share
is needed only when a method changes the shape of all Gaussians, as DN-Splatter does (\cref{tab:main}).

\section{Additional results}
\label{sec:supp_results}

\noindent\textbf{HM3D.}
Among the six HM3D rooms the cost in PSNR is largest in a bedroom, where the term removes 74\% of the floater mass of
3DGS and costs 1.02\,dB. The textures of the HM3D scans contain the shadows of all capture lights, while the term uses
the single best-supported light. 3DGS also starts with fewer floaters on HM3D than on ReplicaCAD (Share 3.7\% vs.\ 4.9\%),
so there is less to remove and relatively more real geometry at stake.

\noindent\textbf{Denser views.}
\cref{tab:main_dense} repeats the main comparison with 150 training views on iTHOR and 60 on DL3DV. The term still lowers
the floater mass of 3DGS by 62\% on iTHOR and 24\% on DL3DV, with PSNR within 0.4\,dB. With Opacity L1 it is
complementary at this density as well (Mass 41 vs.\ 84 and 57 vs.\ 91), whereas on Floaters No More at 60 DL3DV views it
brings no gain (101 vs.\ 100).

\noindent\textbf{Why confidence weighting does not help.}
\label{sec:supp_conf}
Weighting each surface point by the predictor's confidence $c=|2p-1|$ is a natural way to discount wrong labels, yet it
lowers floater removal on both benchmarks (54 vs.\ 50 and 67 vs.\ 62) and at 150 views (\cref{tab:shadowsrc}). The
confidence is informative: on the training views of the iTHOR rooms it separates correct from wrong \emph{lit} labels,
the only ones the one-sided term acts on, with an AUROC of 0.92 (0.79 on ReplicaCAD). But wrong lit labels are rare
(5\% of predicted-lit pixels), and weighting only lowers their share of the loss to 3.5\%. Meanwhile it removes 7--15\% of
the total weight, most of it near shadow boundaries (mean $c$ of 0.86 vs.\ 0.95 away from them on iTHOR, 0.77 vs.\ 0.88
on ReplicaCAD). Those lit points just outside a cast shadow constrain the free space next to the occluder, where floaters
sit. Shadow dilation and the adaptive bias already absorb boundary errors, so the weighting mainly weakens the most
useful constraints.

\noindent\textbf{Shadows as a brake on carving.}
\cref{fig:vis_appendix} compares predicted shadow maps with the all-lit control on held-out views. With all pixels lit,
the term removes as many or more floaters in three of the four scenes, but on the real DL3DV scenes it sees through about
twice as much of the real surface (37\% vs.\ 19\% in the coffee shop, 28\% vs.\ 13\% in the reception; blue). The
predicted shadows exempt the shadowed side of real occluders from carving.

\section{Extended related work}
\label{sec:supp_related}

This section expands \cref{sec:related}.

\noindent\textbf{Floater removal.}
Floaters, semi-transparent primitives in free space that explain the training views but corrupt novel views and geometry, are a long-standing failure mode of radiance fields.
In the NeRF era, they were countered with regularizers on the density along each ray: the distortion loss of mip-NeRF~360~\cite{barron2022mipnerf360} concentrates the ray weights, and FreeNeRF~\cite{yang2023freenerf} penalizes density close to the camera.
Floaters No More~\cite{philip2023floaters} traces near-camera floaters to the larger gradients that regions near the camera receive and rescales them.
Nerfbusters~\cite{warburg2023nerfbusters} shows that standard benchmarks hide floaters, proposes an evaluation with separate capture and test trajectories, and removes floaters with a 3D diffusion prior; Bayes' Rays~\cite{goli2024bayesrays} removes them post hoc by thresholding a spatial uncertainty field.
3DGS~\cite{kerbl3Dgaussians} inherits the problem.
Most remedies act on the population of Gaussians: opacity sparsity regularization~\cite{kheradmand20243d}, utilization-based pruning~\cite{sabour2024spotlesssplats}, and revised densification and pruning rules~\cite{ye2024absgs,fang2024minisplatting}.
In the sparse-view regime, where floaters are most severe, FSGS~\cite{zhu2024fsgs}, SparseGS~\cite{xiong2023sparsegs}, DNGaussian~\cite{li2024dngaussian} and depth-regularized 3DGS~\cite{chung2024depthreg} add monocular depth priors, and DN-Splatter~\cite{turkulainen2025dnsplatter} adds depth and normal priors for indoor scenes.
Recent work targets floaters in 3DGS directly, through opacity and depth consistency~\cite{wang2025stablegs}, frequency analysis of under-optimized Gaussians~\cite{wang2025lowfrequency}, isolation-aware pruning with multi-view consistency for indoor scenes~\cite{yang2026tidigs}, a floater-removal module for feed-forward indoor 3DGS~\cite{wang2026freesplatpp}, and post-hoc cleanup of trained scenes~\cite{shivottam2026cleangs}.
All of these methods draw their signal from the same input images, either through photometric and multi-view consistency or through priors predicted from those images.
Patronus adds a different physical cue: the lighting of the scene.
Because it is a single loss term on opacities, it is complementary to these methods; we evaluate it on top of 3DGS, opacity regularization, Floaters No More, FSGS and DN-Splatter (\cref{sec:rq4}).

\noindent\textbf{Shadows in 3D vision.}
Shadows have long been used as a cue for shape.
Early work derived geometric constraints from shadows in line drawings and images~\cite{shafer1983shadows}, and shadow carving~\cite{savarese2001shadow,savarese2007shadow} refines a visual hull by removing volume that would place a shadow where none is observed, the same principle our loss follows.
Neural fields revived this idea under controlled lighting.
Tiwary~\etal~\cite{tiwary2022shadows} recover shape from shadows alone with known light positions, while S$^3$-NeRF~\cite{yang2022s3nerf} and ShadowNeuS~\cite{ling2023shadowneus} reconstruct neural fields or SDFs from images of a static scene under several known point lights, supervising geometry through shading and shadow rays.
Inverse-rendering methods model light visibility to separate shadows from reflectance: NeRV~\cite{srinivasan2021nerv} and NeRFactor~\cite{zhang2021nerfactor} learn visibility fields for relighting, Gardner~\etal~\cite{gardner2024neusky} use sky visibility so that shadow errors supervise lighting and geometry of outdoor scenes, and UrbanIR~\cite{lin2025urbanir} uses a visibility loss that also reduces floaters in urban scenes.
In satellite photogrammetry, where the sun direction is known from the image metadata, S-NeRF~\cite{derksen2021snerf}, Sat-NeRF~\cite{mari2022satnerf} and EO-NeRF~\cite{mari2023eonerf} render sun shadows from the geometry so that observed shadows refine the surface, and S-EO~\cite{masquil2025seo} supplies predicted shadow masks as additional supervision.
For 3DGS, shadows have so far been used in specific domains: EOGS~\cite{aira2025eogs} and ShadowGS~\cite{luo2026shadowgs} cast sun shadows for satellite imagery, S$^3$C-GS~\cite{du2026s3cgs} calibrates the sun from shadows in multi-time drone captures, Gaussian Shadow Casting~\cite{bolanos2024gaussianshadow} renders shadows of animated human avatars, and relightable Gaussian methods~\cite{gao2024relightable,liang2024gsir,bi2024gs3} compute visibility to render shadows under new lights.
These methods either require known or controlled lights, or model shadows to explain appearance.
We instead use shadows of uncontrolled indoor lights in ordinary captures: a learned predictor provides both the shadow maps and the lights, and the shadows enter only as a one-sided constraint that removes opacity from lit space.

\end{document}